\pdfoutput=1
\documentclass[10pt,twocolumn,letterpaper]{article}
\usepackage[pagenumbers]{cvpr}

\usepackage{microtype}
\usepackage{graphicx}
\usepackage{subcaption}
\usepackage{booktabs}
\usepackage{makecell}

\usepackage{amsmath}
\usepackage{amssymb}
\usepackage{mathtools}
\usepackage{amsthm}
\usepackage{algorithm}
\usepackage{algorithmic}

\theoremstyle{plain}
\newtheorem{theorem}{Theorem}[section]
\newtheorem{proposition}[theorem]{Proposition}

\theoremstyle{definition}

\newtheorem{assumption}[theorem]{Assumption}
\theoremstyle{remark}

\newcommand{\R}{\mathbb{R}}
\newcommand{\hs}{\hat{s}}
\newcommand{\E}{\mathbb{E}}

\definecolor{cvprblue}{rgb}{0.21,0.49,0.74}
\usepackage[pagebackref,breaklinks,colorlinks,allcolors=cvprblue]{hyperref}
\usepackage[capitalize,noabbrev]{cleveref}
\crefname{assumption}{Assumption}{Assumptions}
\crefname{appendix}{App.}{Apps.}\Crefname{appendix}{Appendix}{Appendices}
\crefname{subappendix}{App.}{Apps.}\Crefname{subappendix}{Appendix}{Appendices}

\title{Short Hops, Long Plans: Training-Free Long-Horizon\\Planning with JEPA World Models}
\author{Tal Oved \qquad Lior Wolf\\
Tel Aviv University}

\begin{document}
\maketitle

\begin{abstract}
JEPA world models plan well from pixels at the short horizon of their benchmarks. We reproduce Hamiltonian JEPA and find its success on PushT drops from 92\% to 31\% and 17\% (500 test episodes) when the goal is moved from 25 to 50 and 75 environment steps away. The simulator reveals two failures. With the standard short horizon, the planner makes little progress toward a distant goal, even with the true simulator as its model; with a horizon long enough to reach the goal, prediction errors grow quickly and the planner exploits them. In our tests, planning further ahead, searching beyond the default budget and averaging trained models do not help at long horizons. We therefore plan over a graph of offline data and let the world model plan only short hops toward its waypoints. The latent decides which states are linked, but paths cost one per recorded transition and two per neighbour edge: summed latent distances make far goals look close where the latent saturates (TwoRoom) and favour routes that keep switching episodes (PushT). Without additional training, the planner raises HamJEPA's success on 200 paired episodes at 50 steps from 29\% to 70\% and at 75 steps from 15\% to 63\% (three seeds), within one point of direct planning in the standard setting. It also improves TwoRoom and transfers with the same settings to LeWM and Sub-JEPA. Code: \href{https://github.com/TalOved1/Short_Hops_WM}{GitHub}.
\end{abstract}

\section{Introduction}

\begin{figure*}[t]
\centering
\includegraphics[width=\textwidth]{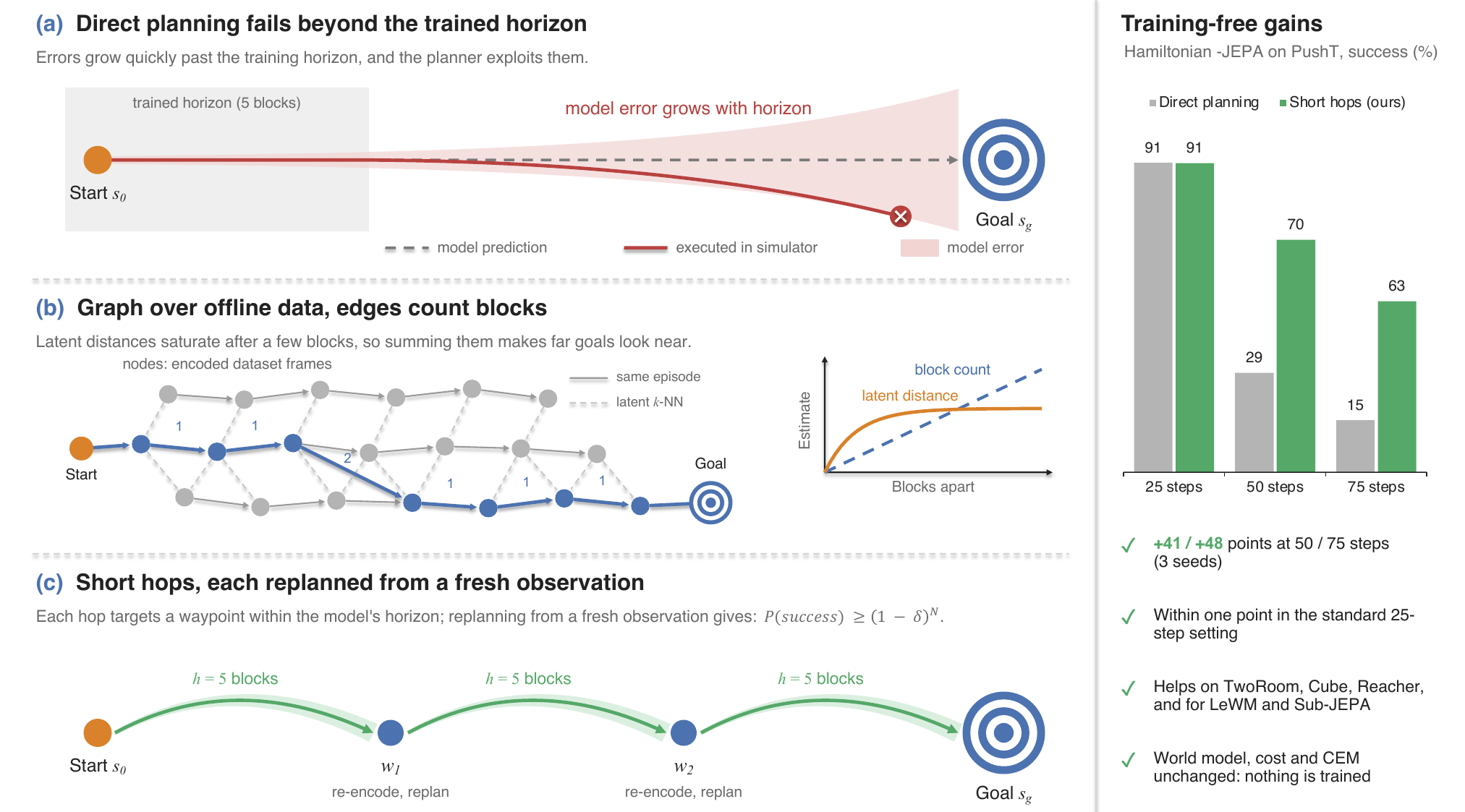}
\caption{Short hops, long plans. \textbf{(a)}~Planning straight at a distant goal fails: a short horizon gives a weak cost, and a long one compounds model error. \textbf{(b)}~We plan over a graph of encoded dataset frames. The latent only decides which frames are linked; paths are scored by counting blocks (one per block along an episode, two per neighbour edge) instead of summing latent distances, which make far goals look near on TwoRoom and favour routes that keep switching episodes on PushT. \textbf{(c)}~The world model only plans hops of $h = 5$ blocks toward graph waypoints, replanning from a fresh observation after each. \textbf{Right:}~without any training, HamJEPA's success on PushT rises from 29\% to 70\% at 50 steps and from 15\% to 63\% at 75 steps (three seeds), and leaves the standard 25-step setting within one point.}
\label{fig:intro}
\end{figure*}

A world model that predicts the consequences of actions lets an agent plan by imagination: sample candidate action sequences, roll them forward in the model, and execute the one that ends closest to the goal \citep{lecun2022path, zhou2025dinowm, sobal2025pldm}. Joint-embedding predictive architectures (JEPAs) make this possible from pixels without reconstructing images, and recent action-conditioned JEPAs plan reliably on manipulation and navigation benchmarks \citep{maes2026lewm, zhang2026deltajepa, zhao2026subjepa, zoabi2026hjepa}.

These benchmarks share a short horizon. In the protocol used by LeWM, Delta-JEPA and Hamiltonian JEPA (HamJEPA; not to be confused with the hierarchical H-JEPA of \citet{zhang2026hierjepa}), the goal is 25 environment steps away, the planner looks five action blocks ahead, and the model is trained on five-block rollouts. We asked what happens when the goal is further away (\cref{fig:intro}). On PushT, HamJEPA's success falls from 92\% to 31\% at 50 steps and to 17\% at 75 steps. Giving the planner a horizon long enough to reach the goal makes things worse: at 50 steps, a ten-block horizon halves success relative to a five-block one.

In this work, we explain that failure and fix it without training. Because PushT is simulated, every plan the model proposes can be executed and scored against the true dynamics, which separates model error from planner error. \cref{sec:diagnosis} finds three problems. The open-loop error grows quickly beyond the training horizon (the squared error by about 17--19\% per block), and the predictor is locally expansive: its Jacobian stretches some directions seven-fold in a single block. The planner exploits these errors: at a ten-block horizon, a third or more of all plans are scored above the expert's own actions and then fail in the simulator. And the failures are shared: three independently trained models fail on the same long tasks, and averaging their costs does not help. These findings concern long planning horizons. With the standard five-block horizon there is no long rollout to exploit, and direct planning still fails. Replacing the model by the true simulator shows that at this horizon the failure is mostly the objective rather than the model: under HamJEPA's own latent cost, exact dynamics do no better than the model at 75 steps (15\% against 16\%), and planning toward graph waypoints helps both by about 40 points (\cref{tab:simplanner}). Our proposed method avoids both problems, since the model only has to reach targets a few blocks away.

\cref{sec:analysis} gives three short results. A Lipschitz bound shows how errors can compound when the one-step map stretches its input. Picking the best of many noisy candidates makes the predicted cost of the chosen plan optimistic, more so with larger model error and more candidates. When a task is split into short hops, each replanned from a fresh observation, the hop failure probabilities add up under stated assumptions.

The last statement suggests the fix (\cref{sec:method}). We build a graph over states from the offline dataset, find a short path to the goal, and ask the world model only to reach the next waypoint a few blocks away. Framing past experience as a graph provides a natural foundation for our planner \citep{savinov2018sptm, eysenbach2019sorb, emmons2020sgm, opryshko2025ttgs}; counting edges on the shortest path is SPTM's choice \citep{savinov2018sptm}. We ask what such a planner needs when the local planner is an unmodified JEPA world model with CEM. What it needs follows from a property of JEPA latents. Their distances saturate after a few blocks, and on one environment after less than one, so a graph that sums latent distances believes every goal is close. The latent still tells which states are neighbours where it can no longer tell how far apart they are. Summed latent distances fail in two ways. Where the latent saturates within a block, as for LeWM on TwoRoom, they make every goal look close, so the planner never asks for a waypoint. Where it saturates more slowly, as on PushT, waypoints are proposed, but the cheapest path by latent distance is a poor one (\cref{tab:mech}). We therefore link each state to its nearest neighbours in latent space and score paths by counting blocks: one per block along a recorded episode and a fixed cost $\phi$ per neighbour edge (91\% of neighbour edges join different episodes). Test-time graph search lower-bounds its value-based distances by one step \citep{opryshko2025ttgs}. On JEPA latents every retained neighbour distance falls below $\phi = 2$, so the bound becomes the whole edge cost.

\textbf{Contributions.}
\begin{itemize}
\item A ground-truth diagnosis of HamJEPA's long-horizon failures across benchmarks: expansive dynamics, planner exploitation that grows with horizon, and failures shared by independently trained models (\cref{sec:diagnosis}).
\item An analysis: an error-compounding bound, the optimism of the selected plan's cost, and a union bound for hops replanned from observations (\cref{sec:analysis}).
\item A training-free graph planner for frozen JEPA world models. We find that JEPA latents reliably identify graph neighbours but fail at weighting paths: they saturate on TwoRoom, and on PushT summed distances choose routes that keep switching episodes (\cref{tab:mech,app:decomp}). Our method raises HamJEPA's success on 50- and 75-step PushT by 41 and 48 points, mitigates direct planning degradation where it is strong on other environments, and transfers directly to LeWM and Sub-JEPA. Furthermore, it beats flat planners and H-JEPA-2 and is not significantly different from the trained two-level HWM-2 hierarchy without any training (\cref{sec:sota}). Ablations confirm our routing mechanism beats temporal-only and latent-distance graphs (\cref{sec:ablations}).
\end{itemize}

\section{Background: HamJEPA and latent planning}
\label{sec:background}

HamJEPA \citep{zoabi2026hjepa} encodes each frame $x_t$ with a vision transformer into a code $h_t \in \R^{D}$ that is normalized to a sphere and kept near isotropic by a Bures-Wasserstein penalty. The planning state is a fixed orthonormal slice of that code, $s_t = U^\top h_t \in \R^r$. A port-Hamiltonian step predicts the next state,
\begin{equation}
\hs_{t+1} = s_t + \Delta t\big[(J - R(c_t))\nabla_s H(s_t, v_t) + G(c_t)\,\bar a_t\big],
\label{eq:hjepa}
\end{equation}
where $J$ is the canonical symplectic matrix, $R \succeq 0$ is a learned dissipation, $H$ a learned energy, $v_t = s_t - s_{t-1}$ the finite-difference velocity, $c_t = [s_t, v_t]$, and $G$ an input port with orthonormal columns. The action $\bar a_t$ is the mean control over a block of five environment steps. Training minimizes an open-loop prediction loss over $K = 5$ blocks plus port-inverse consistency (PIC), which reads the action back through $G^\top$ \citep{zoabi2026hjepa}.

At test time, the cross-entropy method (CEM) \citep{rubinstein1999cem} searches over action sequences $a = (\bar a_0, \dots, \bar a_{H-1})$ to minimize
\begin{equation}
\hat C_H(a) = \lVert \hs_H(a) - s_g \rVert^2,
\label{eq:cost}
\end{equation}
where $\hs_H(a)$ is the state after $H$ predicted blocks and $s_g$ the encoded goal image. The first blocks of the best sequence are executed, the new observation is encoded, and the process repeats. In the standard protocol $H = 5$ and the goal is 25 steps away.

\section{Diagnosing the long-horizon failure}
\label{sec:diagnosis}

\paragraph{Reproduction.} We trained HamJEPA on PushT \citep{chi2023diffusion} with the released code and settings (rank 192, ten epochs, seeds 3072, 7 and 11) and evaluated it on the same 500 test episodes. We obtain $92.5 \pm 0.6\%$ against $90.4 \pm 0.6\%$ in the paper. Re-evaluating a checkpoint changes 2 of 500 episodes, and retraining the final epoch changes 13, so this difference is not evaluation noise. We use these checkpoints throughout. The other three benchmark tasks also reproduce (\cref{tab:repro}); Reacher only does so with the MuJoCo version the dataset was rendered with, a detail we report in \cref{app:impl} because it silently costs both models about 20 points.

\paragraph{Longer goals.} We moved the goal to 50 and 75 environment steps (10 and 15 blocks) and gave the episode twice that many steps, as in the standard protocol. \cref{tab:horizon} shows the result. Success collapses, and a horizon long enough to reach the goal in one plan is worse than a short one. Doubling the number of CEM samples does not change this (16.0\% to 15.8\% and 15.8\% to 14.8\% on the two seeds), and larger budgets give no clear gain beyond the default (\cref{app:budget}).

\begin{table}[t]
\caption{HamJEPA on PushT with goals further away. Success in \% over 500 episodes, seeds 3072 / 7.}
\label{tab:horizon}
\vskip 0.1in
\begin{center}
\begin{small}
\begin{tabular}{lccc}
\toprule
Goal distance & $H=5$ & $H=10$ & $H=15$ \\
\midrule
25 steps & 91.8 / 92.4 & -- & -- \\
50 steps & 32.4 / 29.4 & 16.0 / 15.8 & -- \\
75 steps & 16.2 / 17.6 & -- & 9.6 / 9.0 \\
\bottomrule
\end{tabular}
\end{small}
\end{center}
\vskip -0.1in
\end{table}

\paragraph{Errors compound.} On held-out windows, the median open-loop error $\lVert s_{t+k} - \hs_{t+k}\rVert^2 / r$ is 0.017 at $k=1$ and 0.026 at $k=5$, then 0.065, 0.14 and 0.28 at $k = 10, 15, 20$, roughly doubling every four to five blocks past the training horizon. The spectral norm of the Jacobian of the $k$-step rollout with respect to the current state, by central finite differences with the previous state held fixed so that the velocity input changes too, is 7.2 at $k=1$ and 22.7 at $k=10$ (seed 3072), and every window we measured is expansive. Without actions, 90--99\% of rollouts leave the data region by step 100. Over the first 40 of those steps the learned energy decreases while the state norm grows, so the energy does not bound the state.

\paragraph{The planner exploits the model.} An inaccurate model need not make the planner fail, if its errors leave the ranking of candidates intact. We tested this directly. For random candidates drawn from CEM's initial distribution, the model always ranks the expert's own actions first, and its ranking agrees with true outcomes (Spearman 0.71--0.78 at every horizon). The problem appears only after optimization. We ran CEM to convergence and executed both the resulting plan and the expert's actions open-loop in the simulator (\cref{tab:exploit}). At a ten-block horizon, 33--42\% of plans are scored by the model as better than the expert yet fail in reality, and their predicted latent trajectories sit 1.5 times as far from the nearest real encoded frame as the expert's do, and about twice as far at $H=15$. Not every failure is of this kind. In the remaining failures CEM does not even find a plan the model scores above the expert, a failure of search. Raising the number of samples reduces these search failures but leaves the exploited third unchanged (\cref{app:budget}): the planner finds regions where the model is wrong and steers into them, and more search does not stop it.

\begin{table}[t]
\caption{CEM-optimized plans against the expert's actions, both executed in the simulator (64 windows, two seeds; ranges over seeds). ``Exploited'': the model prefers the plan to the expert, but the plan fails. ``NN dist.'': distance of predicted latents to the nearest real encoded frame, plan / expert, averaged over the two seeds.}
\label{tab:exploit}
\vskip 0.1in
\begin{center}
\begin{small}
\setlength{\tabcolsep}{4pt}
\begin{tabular}{lccc}
\toprule
 & $H=5$ & $H=10$ & $H=15$ \\
\midrule
Plan success (\%) & 84--91 & 30--33 & 3--9 \\
Expert success (\%) & 98 & 97--98 & 95--98 \\
Exploited (\%) & 9--14 & 33--42 & 27--44 \\
NN dist. (plan / expert) & 2.3 / 2.3 & 4.2 / 2.8 & 7.0 / 3.6 \\
\bottomrule
\end{tabular}
\end{small}
\end{center}
\vskip -0.1in
\end{table}

\paragraph{The failures are shared.} Three independently trained models, which differ in encoder, slice and initialization, fail on the same long-horizon tasks. Averaging their normalized costs (a separate run on the windows of seed 3072, so the single-model numbers differ slightly from \cref{tab:exploit}) raises success at $H=5$ from 81\% to 92\% but changes nothing at $H=10$ (41\% to 38\%) or $H=15$ (3\% to 2\%). Averaging their costs does not remove the long-horizon errors, though we did not measure how correlated the errors are.

\section{Analysis}
\label{sec:analysis}

Three short results organize these observations; full statements and proofs are in \cref{app:analysis}. A Lipschitz bound shows how errors can compound when the one-step map stretches its input. The optimizer's curse makes the predicted cost of the selected plan optimistic, more so with larger model error and more candidates. A union bound shows that hops replanned from fresh observations fail with probability at most $N\delta$, under assumptions we do not verify for our graph. They give intuition, not guarantees for \cref{alg:hops}.

\section{Planning over short hops}
\label{sec:method}

\cref{thm:hops} needs waypoints that are reachable from one another in a few blocks, and a way to decide when a goal is far enough to need them. The offline dataset provides the waypoints. Consecutive block-aligned frames of an episode are reachable by construction, and nearby frames of different episodes usually are too.

\paragraph{The graph.} Nodes are encoded dataset frames taken every five steps, from training episodes only, and the test episodes are excluded from it. Each node links to its successor in the same episode, and to its $k = 8$ nearest neighbours in latent space so that paths can switch between episodes. Dijkstra's algorithm on this graph gives a path to the goal and an estimate $d$ of the number of blocks it takes.

\paragraph{Neighbours from the latent, costs from the data.} The natural weight for a neighbour edge is its latent distance in units of $d_1$, the median distance between consecutive blocks. This assumes that latent distance grows in proportion to the number of blocks, and it does not. Measured between two frames of the same episode, the median latent distance saturates quickly as their gap grows. On PushT it reaches 90\% of the distance between random frames after three blocks for HamJEPA and six for LeWM; on TwoRoom with LeWM, one block is already 88\% of the way (``sat.'' in \cref{tab:calib}). Beyond this radius the latent tells us that two states are far apart, but not how far. Neighbour distances, in contrast, are tiny (0.4 on TwoRoom against $d_1 = 17.2$), so a path can cross the whole room on a chain of near-free neighbour edges. The graph then estimates 3.8 blocks for a goal that is 10 blocks away and never proposes a waypoint. The same tiny costs also decide the route. A neighbour edge usually joins two episodes, and with summed distances a path can change episode at almost no cost, so on PushT its first five edges change episode 2.3 times on average, against 1.1 when each neighbour edge costs $\phi$ (\cref{app:decomp}).

We therefore use the latent to choose edges but not to weigh them. A successor edge costs one block, and a neighbour edge costs $\phi \ge 1$ blocks whatever its latent distance. Formally $w_{ij} = \max(\lVert s_i - s_j\rVert / d_1,\, \phi)$, and since neighbour distances lie far below one block (median $0.23\,d_1$ on HamJEPA PushT) and we drop neighbour edges longer than $2 d_1$, with $\phi = 2$ every neighbour edge costs exactly $\phi$. Dijkstra then counts blocks, with an extra charge for switching between episodes. $\phi$ is therefore a penalty on neighbour edges: a neighbour edge does not take two blocks to cross. Test-time graph search lower-bounds its value-based distances by one step, because no transition takes fewer than one action \citep[App.~B]{opryshko2025ttgs}. On JEPA latents the same bound replaces the distance on every neighbour edge. If every edge joins states that are reachable from each other in one block, the weight of a path is then an upper bound on the number of blocks it needs. A path with $n$ edges takes at most $n$ hops of one block, and its weight is at least $n$. We treat $\phi$ as a hyperparameter and choose it once, on held-out PushT episodes of one model: every value we tried (2, 3 and 5) scores above 1 at 75 steps (significantly for 2 and 5), and none changes the 25-step setting (\cref{tab:floorsel}). We use $\phi = 2$, the smallest of these, for every model and task. Summed distances give no such guarantee. They can be much smaller than the true count, and an underestimate is the harmful direction, because it makes a far goal look near. Counting blocks, the median estimates no longer fall below the recorded separation on PushT, and become usable on TwoRoom, where they overestimate short gaps: at five blocks a waypoint is proposed for 72\% of pairs, which is where LeWM TwoRoom gains nothing at 25 steps (\cref{tab:calib}). The reference in \cref{tab:calib} is the separation along a recorded episode, which upper-bounds the true number of blocks because a shorter route may exist. On TwoRoom, summed distances fall far below even this reference. The table does not show that counting blocks recovers the true shortest distance.

\paragraph{Near the boundary.} At every replanning step (\cref{alg:hops}) we encode the current observation, connect it and the goal to their $k$ nearest graph nodes, and run Dijkstra from the start's neighbours; the goal's neighbours are charged their latent distance in blocks. If the goal is more than $h + m$ blocks away, CEM plans toward the $h$-th node along the path, counting graph nodes only (the last node if the path is shorter; choosing the farthest node within $h$ blocks of path cost instead gives the same success, \cref{app:compute}); otherwise it plans toward the goal. A waypoint is a dataset state resembling the goal without being it, for example with the block at a slightly different angle, so aiming at a waypoint when the goal is already within reach can turn a success into a near miss. The margin $m = 2$ guards against this. As a second guard we ask the model: CEM first plans straight at the goal, and if the best plan's predicted final cost is at most $d_1^2$, the model expects to end within one block of the goal and we keep the direct plan. This veto is meaningful only if the latent resolves one block, so we apply it only when $d_1$ is less than half the random-pair distance. Across the twelve model and environment pairs evaluated, this ratio lies between 0.15 and 0.45, except for LeWM and Sub-JEPA on TwoRoom (0.88 and 0.53), where the veto is switched off. The world model, the cost and CEM are unchanged; only the target moves. Nothing is trained.

\begin{algorithm}[t]
\caption{Closed-loop hop planning}
\label{alg:hops}
\begin{algorithmic}
\STATE {\bfseries Input:} world model, graph $\mathcal G$ over dataset latents, goal image $x_g$, hop length $h$, margin $m$, block scale $d_1$, veto switch $v \in \{0, 1\}$ (on iff $d_1$ is below half the random-pair distance)
\STATE $s_g \gets$ encode$(x_g)$
\REPEAT
\STATE $s \gets$ encode(current observation) \COMMENT{CEM also receives the previous frame, as in the benchmark}
\STATE $(p, d) \gets$ Dijkstra in $\mathcal G$ from $s$ to $s_g$ \COMMENT{$d = \infty$ if disconnected}
\STATE $(a, c) \gets$ CEM$(s, s_g, H = h)$
\IF{$d > h + m$ \AND $d < \infty$ \AND ($v = 0$ \OR $c > d_1^2$)}
\STATE $(a, c) \gets$ CEM$(s, p_h, H = h)$ \COMMENT{$p_h$: the $h$-th node along the new path}
\ENDIF
\STATE execute $a$ \COMMENT{all $h$ blocks, as in the benchmark; the path and waypoint are recomputed at the next step}
\UNTIL{goal reached or budget exhausted}
\end{algorithmic}
\end{algorithm}

\begin{table}[t]
\caption{Calibration of graph distances. Pairs of frames from held-out episodes 5, 10 and 15 blocks apart (goals 25, 50, 75 steps). Median graph estimate in blocks, and in brackets the fraction of pairs for which a waypoint is proposed ($d > 7$). ``Sat.'': median distance at a one-block gap divided by the random-pair distance. Costs: summed latent distances, or block counts with $\phi = 2$ (ours).}
\label{tab:calib}
\vskip 0.1in
\begin{center}
\begin{small}
\setlength{\tabcolsep}{3pt}
\resizebox{\columnwidth}{!}{\begin{tabular}{llccc}
\toprule
 & Costs & 5 blocks & 10 blocks & 15 blocks \\
\midrule
HamJEPA & sum & 5.0 (2\%) & 9.3 (96\%) & 13.4 (99\%) \\
\scriptsize PushT, sat.\ 0.42 & count & 5.1 (3\%) & 10.2 (100\%) & 15.2 (100\%) \\
\midrule
LeWM & sum & 5.0 (2\%) & 9.5 (97\%) & 13.9 (100\%) \\
\scriptsize PushT, sat.\ 0.25 & count & 5.1 (3\%) & 10.2 (99\%) & 15.5 (100\%) \\
\midrule
LeWM & sum & 2.4 (0\%) & 3.8 (0\%) & 5.0 (7\%) \\
\scriptsize TwoRoom, sat.\ 0.88 & count & 8.0 (72\%) & 10.1 (95\%) & 13.1 (100\%) \\
\bottomrule
\end{tabular}}
\end{small}
\end{center}
\vskip -0.1in
\end{table}

\section{Experiments}
\label{sec:experiments}

\paragraph{Protocol.} We use the benchmark's own evaluation script and add the hop planner as a drop-in replacement for its CEM solver. Start and goal states come from held-out dataset episodes, the step budget is twice the goal distance, and success is the benchmark's criterion. The planner recomputes the script's test episodes from its seed and excludes them from the graph. The baseline is the unmodified solver, stock receding-horizon CEM, which also re-encodes the observation at every replanning step; the two differ only in the target. Both use the same episodes and the same CEM seed, so every comparison is paired (an extra CEM call changes the later random draws, \cref{app:compute}), and we report the number of episodes solved only by one method and a paired test (\cref{tab:main}). As a second reference we run graph search over the same dataset with edges weighted by latent distance. It shares the graph, the guards, the hop length and CEM with our planner, so the comparison isolates how edges are weighted. It is an ablation of our planner. Prior graph planners differ in distance estimator, graph construction and controller, and test-time graph search already includes the floor \citep{opryshko2025ttgs}. A latent-distance instantiation of test-time graph search, which keeps every edge, never proposes a waypoint on JEPA latents and performs like direct planning (\cref{app:ttgs}).

\subsection{Main results}

\begin{table*}[t]
\caption{Hop planning on three world models, official evaluation, three seeds per cell (one for Sub-JEPA); success in \% (mean over seeds). Direct: the benchmark's CEM planner. Dist.: ablation that weighs edges by latent distance. Ours: the same graph scored by block counts ($\phi = 2$). Paired: episodes solved only by ours / only by direct planning, pooled over seeds. Per-seed results and intervals are in \cref{app:perseed}. All seeds are evaluated on the same episodes, so $p$ treats the episode as the unit: an exact two-sided sign-flip test on the per-episode difference in the number of seeds solved (for Sub-JEPA, one seed, this is McNemar's test). Bold: $p < 0.05$. HamJEPA: 200 episodes per seed. LeWM: 100 episodes per seed, with the released checkpoint and two retrained seeds. Sub-JEPA: the authors' released checkpoint per task, 100 episodes. Reacher uses MuJoCo 3.11 (\cref{app:impl}).}
\label{tab:main}
\vskip 0.1in
\begin{center}
\begin{small}

\setlength{\tabcolsep}{2.6pt}
\begin{tabular}{l ccccc ccccc ccccc}
\toprule
 & \multicolumn{5}{c}{25 steps} & \multicolumn{5}{c}{50 steps} & \multicolumn{5}{c}{75 steps} \\
\cmidrule(lr){2-6} \cmidrule(lr){7-11} \cmidrule(lr){12-16}
Task & Direct & Dist. & Ours & Paired & $p$ & Direct & Dist. & Ours & Paired & $p$ & Direct & Dist. & Ours & Paired & $p$ \\
\midrule
\multicolumn{16}{l}{\textit{HamJEPA}} \\
PushT & 90.8 & 90.7 & 90.5 & 1/3 & 0.62 & 29.2 & 57.5 & \textbf{70.0} & 265/20 & $3{\cdot}10^{-26}$ & 15.3 & 40.2 & \textbf{63.0} & 305/19 & $5{\cdot}10^{-35}$ \\
TwoRoom & 100.0 & 100.0 & 100.0 & 0/0 & 1.0 & 96.2 & 96.7 & \textbf{99.2} & 21/3 & 0.002 & 88.8 & 94.8 & \textbf{99.5} & 64/0 & $5{\cdot}10^{-10}$ \\
Cube & 91.7 & 91.7 & 91.7 & 2/2 & 1.0 & 52.5 & 56.7 & \textbf{62.3} & 67/8 & $2{\cdot}10^{-8}$ & 69.2 & 69.5 & \textbf{73.8} & 31/3 & $2{\cdot}10^{-5}$ \\
Reacher & 86.7 & 86.7 & 87.0 & 6/4 & 0.75 & 95.7 & 96.0 & 95.2 & 10/13 & 0.61 & 96.0 & 96.8 & 97.5 & 14/5 & 0.08 \\
\midrule
\multicolumn{16}{l}{\textit{LeWM}} \\
PushT & 90.7 & 90.7 & 91.7 & 4/1 & 0.50 & 44.7 & 74.3 & \textbf{74.0} & 98/10 & $10^{-10}$ & 18.3 & 66.3 & \textbf{73.7} & 173/7 & $10^{-20}$ \\
TwoRoom & 85.3 & 85.3 & 85.3 & 24/24 & 1.0 & 53.3 & 53.7 & \textbf{79.0} & 84/7 & $9{\cdot}10^{-11}$ & 41.0 & 40.3 & \textbf{85.0} & 137/5 & $10^{-17}$ \\
Cube & 67.3 & 67.3 & 67.7 & 5/4 & 1.0 & 50.7 & 50.3 & 51.7 & 12/9 & 0.64 & 68.3 & 72.0 & \textbf{72.7} & 14/1 & 0.008 \\
Reacher & 79.7 & 79.7 & 80.7 & 7/4 & 0.56 & 94.3 & 93.7 & 97.3 & 15/6 & 0.18 & 85.3 & 85.0 & \textbf{99.3} & 43/1 & $4{\cdot}10^{-6}$ \\
\midrule
\multicolumn{16}{l}{\textit{Sub-JEPA}} \\
PushT & 94 & 94 & 94 & 0/0 & 1.0 & 48 & 72 & \textbf{79} & 32/1 & $8{\cdot}10^{-9}$ & 16 & 69 & \textbf{73} & 57/0 & $10^{-17}$ \\
TwoRoom & 89 & 89 & 89 & 7/7 & 1.0 & 61 & 61 & \textbf{98} & 37/0 & $10^{-11}$ & 34 & 35 & \textbf{95} & 62/1 & $10^{-17}$ \\
Cube & 75 & 76 & 76 & 2/1 & 1.0 & 53 & 57 & 59 & 7/1 & 0.07 & 72 & 78 & 76 & 4/0 & 0.12 \\
Reacher & 86 & 86 & 85 & 2/3 & 1.0 & 95 & 96 & 98 & 3/0 & 0.25 & 86 & 84 & \textbf{99} & 14/1 & $10^{-3}$ \\
\bottomrule
\end{tabular}
\end{small}
\end{center}
\vskip -0.1in
\end{table*}

\cref{tab:main} shows the main result. On HamJEPA, graph search with distance edges recovers part of the long-horizon loss, and counting blocks recovers most of the rest: on every task with a loss to recover, the distance graph lands between direct planning and ours. Where the latent saturates, the distance graph proposes few waypoints, since summed distances make the goal look close. On HamJEPA PushT it proposes waypoints as often as ours does, and the gap comes from the paths it picks: using block counts only for the route recovers the full gain (\cref{tab:mech}). On PushT, where HamJEPA's success collapses as the goal moves away, hop planning more than doubles success at 50 steps and more than triples it at 75, on every seed, while success in the standard setting changes by less than one point (an example episode is in \cref{fig:traj}). The same holds on the other environments wherever direct planning loses ground with distance: on TwoRoom hops bring goals 75 steps away back to almost perfect success, and on Cube they recover about a quarter of the loss at 50 steps, consistently across seeds, and add a few points at 75. On Reacher, HamJEPA barely degrades with distance, and hops have little to repair. Across all tasks and distances, the planner never significantly lowers success. At 25 steps the 95\% bootstrap interval for the change in success, over episodes, lies above $-3$ points in nine of the twelve model and task pairs, and at or above $-7$ in all of them. Compared with $\phi = 1$, the chosen $\phi = 2$ is never significantly worse on the reported episodes and is significantly better in five cells, mostly at 75 steps; at 25 steps it leaves LeWM TwoRoom, where the latent saturates within one block, at the level of direct planning.

The planner needs only an encoder and a CEM solver, so it applies to other JEPA world models without change. The lower half of \cref{tab:main} runs it on LeWM \citep{maes2026lewm} with the same settings, over the released checkpoint and two seeds we retrained with the authors' code. On PushT, where LeWM's direct success falls steeply with distance, hops quadruple success at 75 steps. Here the distance graph comes close to ours (equal at 50 steps, seven points lower at 75): LeWM's PushT latent stays informative over more blocks than HamJEPA's (\cref{tab:calib}), so summed distances already estimate the number of blocks well. On TwoRoom, where the latent saturates within one block, the distance graph rarely proposes a waypoint and stays at the level of direct planning, while counting blocks raises success at 50 steps by almost half and doubles it at 75 steps. On Reacher at 75 steps our planner solves almost every episode, where both other planners fail on about one in seven, and on Cube hops add a few points at 75 steps but do not repair the drop at 50. The gain from counting blocks thus follows the calibration of the latent, as \cref{sec:method} predicts. On a third model, Sub-JEPA \citep{zhao2026subjepa}, run from its authors' released checkpoints (bottom of \cref{tab:main}), hops more than quadruple success at 75 steps on PushT, raise it from 34\% to 95\% on TwoRoom, where the distance graph again stays at the level of direct planning, and solve almost every Reacher episode at 75 steps.

We first reproduced HamJEPA's published baselines on all four tasks in the standard setting (\cref{tab:repro}).

\textbf{Planning with the true simulator.}
Direct planning fails at the standard five-block horizon, where there is no long rollout to exploit. To separate a weak short-horizon objective from model error, we replace the world model by the PushT simulator itself: CEM scores each candidate by executing it in the simulator from the true state, with the cost measured in the units of the success test. Everything else is as in the benchmark (100 episodes, five-block horizon, all five blocks executed before replanning). The waypoints are those of our HamJEPA graph, given as true states. \cref{tab:simplanner} also scores the simulator's rollouts with HamJEPA's own latent cost, and runs HamJEPA on the same episodes. Waypoints help in every row. With the latent cost fixed, replacing HamJEPA by the true simulator raises direct planning at 50 steps (22\% to 40\%) but not at 75 (16\% to 15\%), and with waypoints HamJEPA matches the simulator (70\% against 62\%, 57\% against 56\%), since the latent cost suits HamJEPA's own latents better than encoded renders of the simulator. With the true dynamics fixed, the latent cost is weaker than the task cost (40\% against 56\%, 15\% against 34\%). At this horizon the failure is therefore mostly the objective, not the model: a short horizon aimed at a distant goal gives a weak cost, and waypoints fix it independently of the model. Model exploitation matters for longer rollouts (\cref{tab:exploit}).

\begin{table}[t]
\caption{Dynamics and cost of the planner, on the same 100 PushT episodes, five-block horizon. Success in \%, direct planning $\to$ waypoints, with the paired McNemar $p$ of the gain. ``Latent'': HamJEPA's squared latent distance to the encoded target; ``task'': the distance of the success test.}
\label{tab:simplanner}
\vskip 0.1in
\begin{center}
\begin{small}
\setlength{\tabcolsep}{3pt}
\begin{tabular}{llcc}
\toprule
Dynamics & Cost & 50 steps & 75 steps \\
\midrule
HamJEPA & latent & 22 $\to$ \textbf{70} \scriptsize{($6\cdot10^{-13}$)} & 16 $\to$ \textbf{57} \scriptsize{($3\cdot10^{-10}$)} \\
simulator & latent & 40 $\to$ \textbf{62} \scriptsize{($5\cdot10^{-4}$)} & 15 $\to$ \textbf{56} \scriptsize{($8\cdot10^{-10}$)} \\
simulator & task & 56 $\to$ \textbf{70} \scriptsize{(0.02)} & 34 $\to$ \textbf{67} \scriptsize{($2\cdot10^{-6}$)} \\
\bottomrule
\end{tabular}
\end{small}
\end{center}
\vskip -0.1in
\end{table}

\textbf{Goals in the other room.} On TwoRoom, hops help significantly both when start and goal lie in the same room and when the goal is only reachable through the door (\cref{app:rooms}).

\textbf{Where the remaining gap comes from.} Success at 75 steps stays well below the standard 25-step setting. Part of it comes from the graph. We tested the edges the planner uses in the simulator, and about one in seven is not crossed within one block by a CEM controller that uses the simulator as its model, almost all of them among the longer neighbour edges (\cref{app:edges}). The rest is local: even with the true simulator as the model and the same waypoints, planning reaches 67\% at 75 steps (\cref{tab:simplanner}), and HamJEPA with hops reaches the same success as the simulator under the latent cost.

\subsection{Comparison with long-horizon methods}
\label{sec:sota}

Published long-horizon numbers on PushT are not comparable across papers: with the same flat LeWM planner, reported success at 75 steps ranges from 3.5\% \citep{masip2026ffjepa} to 40\% \citep{zhang2026hierjepa}, because goal sampling, step budget, planner and success check all differ. We therefore compare on each method's own protocol. \textit{Hierarchical models.} \citet{zhang2026hierjepa} release their PushT tasks, evaluation code and checkpoints, including a flat LeWM and hierarchical models (H-JEPA and HWM). We run our planner on their flat LeWM inside their evaluation, on 50 tasks with their 90-step budget and gradient-based planner, changing only the planner's goal.

\textbf{Hierarchical world models.} \cref{tab:hier} gives the result on the hierarchical protocol. With no training, hops on the flat model score above the flat planner and H-JEPA-2, which learns a second level end to end, and are not significantly different from HWM-2, which trains a second level on top of the frozen flat model. The three seeds share the same 50 tasks, so we test at the task level. The gains over the flat planner and H-JEPA-2 are significant, and the comparison with HWM-2 is inconclusive. Our reruns of their models land within nine points of their reported numbers, with HWM-2 doing better than reported, so our planner is also above all reported numbers (56.0 against at most 45.3).

\textbf{A different local planner.} Hops only change the goal handed to the local planner, so they apply to planners other than CEM. GRASP \citep{psenka2026grasp} plans by gradient descent on both actions and intermediate states and trains nothing. We run its released LeWM adapter on the released LeWM PushT checkpoint with its own settings (750 gradient steps, state and action learning rates 0.1 and 0.005, a gradient refinement every 50 steps; we batch the environments, which leaves the algorithm unchanged), once under its own protocol (one open-loop plan) and once replanning every five blocks, and then add our hops to the replanning variant (\cref{tab:grasp}). Hops do not change GRASP significantly at 25 steps and help it at 50 and 75: at 75 steps GRASP alone almost never succeeds, while GRASP with hops solves close to half of the episodes.

\begin{table}[t]
\caption{GRASP as the local planner, released LeWM, PushT, 50 episodes each, success in \%. \textit{Own}: one open-loop plan, as released; \textit{replan}: every five blocks. \textit{Paired}: + hops vs replan, episodes only one solves, exact McNemar $p$.}
\label{tab:grasp}
\vskip 0.1in
\begin{center}
\begin{small}
\setlength{\tabcolsep}{3pt}
\begin{tabular}{lccc}
\toprule
 & 25 steps & 50 steps & 75 steps \\
\midrule
GRASP, own & 32 & 24 & 8 \\
GRASP, replan & 70 & 36 & 8 \\
+ hops & 74 & \textbf{54} & \textbf{46} \\
\midrule
Paired & 2/0 & 9/0 & 19/0 \\
\quad $p$ & 0.50 & $4\cdot10^{-3}$ & $4\cdot10^{-6}$ \\
\bottomrule
\end{tabular}
\end{small}
\end{center}
\vskip -0.1in
\end{table}

\begin{table}[t]
\caption{Hierarchical PushT protocol of \citet{zhang2026hierjepa}: their 50 tasks at 75 steps, 90-step budget, their evaluation code, gradient planner and released checkpoints (seeds 42, 43, 44). Ours changes only the goal handed to their planner on the flat model and trains nothing. Success in \% per seed and mean. \textit{Tasks}: tasks on which ours succeeds in more / fewer seeds than the other method; $p$ from a task-level sign-flip permutation test, since the three seeds share the 50 tasks. \textit{+ hops} is the flat LeWM with our planner.}
\label{tab:hier}
\vskip 0.1in
\begin{center}
\begin{small}
\setlength{\tabcolsep}{3pt}
\resizebox{\columnwidth}{!}{\begin{tabular}{lccccc}
\toprule
 & Trains & Seeds 42 / 43 / 44 & Mean & Reported & Tasks ($p$) \\
\midrule
Flat LeWM & -- & 32 / 44 / 52 & 42.7 & 40.0 & 20/6 (0.006) \\
H-JEPA-2 & yes & 28 / 44 / 46 & 39.3 & 45.3 & 24/11 (0.005) \\
HWM-2 & yes & 52 / 46 / 54 & 50.7 & 42.0 & 18/15 (0.43) \\
\midrule
\textbf{+ hops (ours)} & -- & 48 / 54 / 66 & \textbf{56.0} & -- & -- \\
\bottomrule
\end{tabular}}
\end{small}
\end{center}
\vskip -0.1in
\end{table}

\cref{tab:mech} compares the planner with temporal-only, latent-distance and $\phi = 1$ graphs, locating its gain in route choice. \cref{sec:ablations} varies one component of the planner at a time: hop length, edge weights, the two guards, the number of neighbours and the amount of data, and the waypoint choice.

\textbf{Training on longer rollouts.} A predictor trained on 15-block rollouts plans no better toward distant goals on its own, but is a better short-hop planner and, combined with hops, gives the best 75-step result in this comparison (\cref{app:runA}).

\section{Related work}

\textbf{JEPA world models.} LeWM \citep{maes2026lewm}, Sub-JEPA \citep{zhao2026subjepa}, Delta-JEPA \citep{zhang2026deltajepa} and HamJEPA \citep{zoabi2026hjepa} learn action-conditioned latent dynamics from pixels and plan with CEM; PLDM \citep{sobal2025pldm} and DINO-WM \citep{zhou2025dinowm} are close relatives. All are evaluated at short horizons. \citet{toso2026unstable} study which latent modes a JEPA must keep to be controllable.

\textbf{Long-horizon error and stability.} Compounding multi-step error is a classical problem in model learning \citep{venkatraman2015dad}. Recent work constrains latent dynamics spectrally \citep{li2026koopmandreamer}, adds soft Hamiltonian structure \citep{tang2026hamworld, greydanus2019hnn}, or characterizes when a latent world model is predictable enough to control \citep{you2026predictability}. Our negative result (\cref{sec:structure}) suggests that hard stability constraints can cost more than they return on contact-rich tasks.

\textbf{Exploitation and pessimism.} Model-based RL counters exploitation with ensembles and uncertainty penalties \citep{chua2018pets, yu2020mopo} or with behaviour priors \citep{argenson2021mbop}. In our experiments, averaging the costs of an ensemble did not help at long horizons; we did not test uncertainty-penalized or pessimistic ensemble planning. \cref{prop:curse} is the optimizer's curse \citep{smith2006optimizer} applied to planning. D-JEPA \citep{liu2026djepa} studies a related gap: a latent model can predict accurately and still rank candidate plans wrongly, and it learns small corrections from executed outcomes, while we leave the model unchanged.

\textbf{Long-horizon world-model planning.} Concurrent work extends JEPA planning to distant goals by training additional components. Hierarchical models learn slower latent dynamics proposing subgoals for a fast low-level planner, either on top of a frozen world model \citep{zhang2026hwm} or end to end with a separate representation per level \citep{zhang2026hierjepa}. FF-JEPA trains an action-free subgoal predictor on successful demonstrations \citep{masip2026ffjepa}, VLWM trains a single predictor to jump variable distances \citep{du2026vlwm}, and PILOT draws subgoals from a fine-tuned video model and initializes the planner with a learned policy \citep{liu2026pilot}. Others reshape the latent space or the predictor so that long rollouts become easier \citep{wang2026straightening, feng2026parallel}. These methods differ widely in goal sampling, step budget and planner, so their published numbers are not directly comparable to each other or ours (\cref{sec:sota}). Our planner trains nothing; on the one protocol with released code and checkpoints it beats one trained hierarchical model and is not significantly different from the other (\cref{sec:sota}).

\textbf{Planning over experience.} Graphs over past observations have been used for navigation \citep{savinov2018sptm}, combined with goal-conditioned value functions \citep{eysenbach2019sorb, emmons2020sgm}, and recently as a training-free wrapper for offline goal-conditioned RL \citep{opryshko2025ttgs}, which builds a graph over offline states, floors its value-based edge distances at one step, and hands local subgoals to a frozen policy; with latent distance as its signal it never proposes a subgoal on JEPA latents (\cref{app:ttgs}). Our planner belongs to this line; what we add is evidence specific to JEPA world models: why they fail at distant goals, the saturation of their latent distances, so the latent can choose a graph's edges but should not weigh them, and results with an unmodified world model and CEM across three JEPA models. Collocation \citep{rybkin2021latco} and gradient-based planners \citep{psenka2026grasp} are complementary ways to avoid long rollouts.

\section{Conclusion and limitations}
\label{sec:conclusion}

JEPA world models plan well at their training horizon and, on PushT and TwoRoom, badly beyond it: with a short horizon direct planning makes little progress toward a distant goal, and with a long one errors compound and the planner selects for them. Planning over short hops between dataset states sidesteps both effects without training, provided the graph counts blocks instead of summing latent distances, which are informative only over a few blocks, and on some environments less than one. Across three world models and four environments, the gains are largest where direct planning degrades with distance (PushT and TwoRoom for every model, Cube at 50 steps for HamJEPA), and small where it does not, and no cell shows a significant drop in success, including the standard setting, though small losses cannot be ruled out (up to about 7 points on TwoRoom and Sub-JEPA Reacher at 25 steps). We evaluate on the four simulated benchmark tasks used by LeWM, Delta-JEPA and HamJEPA \citep{maes2026lewm, zhang2026deltajepa, zoabi2026hjepa}, and make goals harder by moving them further along recorded episodes. A larger temporal separation is not the same as a task with several required stages, such as repositioning before a push or an ordered sequence of manipulations, and we test neither such tasks nor a real robot. The method needs an offline dataset covering the goal path, and on PushT it loses 6 to 17 points with half or a quarter of the episodes, and the model check at most doubles the planning cost, only at replanning steps offered a waypoint: on HamJEPA PushT the planner calls CEM 1.47 times as often as direct planning at 50 steps and 1.67 times at 75 steps. On one A100 GPU this adds 20\% to the wall-clock time of an episode at 50 steps and 29\% at 75 steps, for gains of 41 and 48 points with no training. Spending that compute on direct planning instead, as more CEM samples or more frequent replanning, does not help, and our planner restricted to one CEM call per step keeps its gain (\cref{app:compute}). The graph is built once per task from cached latents (about 1~GB for 4000 PushT episodes). HamJEPA and LeWM results use three seeds per model and task; for LeWM these are the released checkpoint and two seeds retrained with the authors' code, matching it on the standard setting.

\section*{LLM Usage Statement}

During the preparation of this work, we utilized large language models (Claude, Anthropic; GPT, OpenAI) as assistive tools. Specifically, we used these models to write and run scripts for our experiments, statistical analyses, and figure generation, and to edit the text of the paper. We also employed LLMs to simulate peer review feedback to guide our manual revisions. The authors designed the experiments, thoroughly validated all code and statistical outputs, and take full responsibility for the integrity, claims, and final content of this paper.

\bibliography{refs}
\bibliographystyle{ieeenat_fullname}

\clearpage
\onecolumn
\begin{center}
{\Large\textbf{Appendix}}
\end{center}
\vspace{1em}
\appendix
\crefalias{section}{appendix}\crefalias{subsection}{subappendix}

\section{Analysis}
\label{app:analysis}

Three short results organize these observations. They are standard arguments that give intuition and say which quantities to measure; they are not guarantees for \cref{alg:hops}. Proofs are in \cref{app:proofs}.

\paragraph{Errors can compound when the model stretches its input.} Write the one-step model as $\hs_{k+1} = F(\hs_k, a_k)$ (for HamJEPA, whose predictor also reads the velocity $v_k = s_k - s_{k-1}$, the state is the pair $(s_k, s_{k-1})$) and the true latent dynamics as $s_{k+1} = F(s_k, a_k) + w_k$, so $w_k$ is the error the model makes in a single step from a correct state. If $F$ is $L$-Lipschitz in the state along the rollout, the rollout error $e_k = \lVert s_k - \hs_k\rVert$ obeys
\begin{equation}
e_k \;\le\; L^k e_0 + \bar w\,\frac{L^k - 1}{L - 1}, \qquad \bar w = \max_j \lVert w_j\rVert .
\label{eq:gronwall}
\end{equation}
In words: every step adds a fresh error and stretches the old one by at most $L$. For $L \le 1$ errors at most add up (for $L = 1$ the bound reads $e_k \le e_0 + k \bar w$); for $L > 1$ it allows geometric growth but does not imply it: a Jacobian with spectral norm above one stretches some direction, which need not be the direction of the error. Empirically, the HamJEPA predictor has local stretch factors well above one, and the squared error grows by a factor of about 1.17--1.19 per block past the training horizon, which would correspond to \cref{eq:gronwall} with an effective $L \approx 1.09$; this is a description of the measured growth, not an estimate of a Lipschitz constant. Building a predictor with $L \le 1$ is the obvious response; we tried two models with stability guarantees, a passive port-Hamiltonian one (bounded unforced trajectories, which does not by itself make the map non-expansive) and a non-expansive monotone-operator one, and both underfit too badly to plan (\cref{sec:structure}). We therefore leave the model alone and change what it is asked to predict.

\paragraph{Selecting on model error makes the planned cost optimistic.} The planner never sees the true cost $C_H(a) = \lVert s_H(a) - s_g\rVert^2$, only the model's estimate $\hat C_H(a) = C_H(a) + \varepsilon_H(a)$. A planner that picks the minimum of $\hat C_H$ over many candidates preferentially picks candidates whose error $\varepsilon_H$ happens to be negative, a selection effect known in decision analysis as the optimizer's curse \citep{smith2006optimizer}. The following proposition makes the size of this bias explicit.

\begin{proposition}
\label{prop:curse}
Suppose $N$ candidates have the same true cost $c$ and independent model errors $\varepsilon_i \sim \mathcal N(0, \sigma_H^2)$. Let $\hat\imath = \arg\min_i \hat C_H(a_i)$. Then the true cost of the selected plan exceeds its predicted cost by
\[
\E\big[C_H(a_{\hat\imath}) - \hat C_H(a_{\hat\imath})\big] = \sigma_H\, m_N, \qquad m_N = \E\big[\max_{i \le N} Z_i\big],
\]
with $Z_i$ standard normal, and $m_N \le \sqrt{2 \ln N}$ with $m_N / \sqrt{2\ln N} \to 1$.
\end{proposition}

In this idealized model all candidates have the same true cost, so searching harder cannot make the selected plan worse; it only makes its predicted cost more optimistic. The proposition therefore describes optimism, and says nothing about true performance. The optimism scales with the spread $\sigma_H$ of cost errors, which we expect to grow with the horizon, and with the number of candidates $N$. The simulator shows the same pattern: random candidates, which do not select on the error, are ranked well, while optimized plans at long horizons are often scored above the expert and then fail (\cref{tab:exploit}). A larger search budget does not change this: at a ten-block horizon, success rises from 8\% with 75 CEM samples to 25\% with the default 300, and stays there up to 1200 samples (28\%, $p = 0.77$), while the predicted cost of the chosen plan falls from 44.6 to about 39 (\cref{app:budget}).

\paragraph{Short hops compose.} Suppose we split a long task into $N$ hops through waypoints $w_1, \dots, w_N = g$ and, after each hop, encode the new observation and plan the next hop from it. Write $w_0 = x_0$ for the start state, $B_i$ for the set of states within distance $\rho$ of $w_i$ (with $B_0 = \{x_0\}$), and $\mathcal S = B_0 \cup \dots \cup B_{N-1}$ for the states from which a hop can start. Distances are measured in the space where success is tested, so $\rho$ is the success tolerance. Two assumptions describe when this works.

\begin{assumption}[Reliable hops]
\label{ass:hop}
From every state $x \in \mathcal S$ and every target $w_{i+1}$ that $x$ can reach within $h$ blocks, planning with horizon $h$ from the encoded observation of $x$ ends in $B_{i+1}$ with probability at least $1 - \delta$. The probability is over the planner's randomness, and the bound holds whatever happened before the hop began.
\end{assumption}

\begin{assumption}[Valid path]
\label{ass:path}
For every $i = 0, \dots, N-1$, every state in $B_i$ can reach $w_{i+1}$ within $h$ blocks.
\end{assumption}

\begin{theorem}
\label{thm:hops}
Under \cref{ass:hop,ass:path}, closed-loop hop planning with $N$ hops reaches within $\rho$ of the goal with probability at least $(1 - \delta)^N \ge 1 - N\delta$.
\end{theorem}

The proof is a union bound over hops, and its key step is that re-encoding the observation after each hop resets the rollout, so the prediction error of one hop never enters the next. Re-encoding does not remove errors of the encoder itself: if two states with different futures share a code, \cref{ass:hop} fails for one of them. Hops address both failures of \cref{sec:diagnosis}. The model is only asked for $h$ blocks, so long rollouts are never needed, and each hop has a target the planner can reach within its horizon, where the latent cost should be informative. Our main comparisons use the same five-block horizon for direct and hop planning, so their difference measures the second effect, which \cref{tab:simplanner} isolates with the true simulator as the model.

The assumptions are strong, and we do not verify them for our graph. Graph waypoints are a different task distribution from benchmark goals, states within $\rho$ of a waypoint need not lie in the data support, and \cref{ass:path} fails for the edges that a simulator-based controller does not cross (\cref{app:edges}). $N$ counts executed hops, which need not equal the goal distance divided by $h$ because the planner replans. The theorem suggests a trade-off in hop length but not where its optimum lies, which we measure empirically (\cref{sec:ablations}).

\section{Training on longer rollouts}
\label{app:runA}

\begin{table}[t]
\caption{Longer-rollout training as a baseline (seed 3072, 64 windows, our closed-loop evaluator, distance-weighted graph). Both predictors share the frozen encoder; K5 is retrained on 5-block rollouts, K15 with a curriculum from 5 to 15 blocks.}
\label{tab:runA}
\vskip 0.1in
\begin{center}
\begin{small}
\begin{tabular}{lcccc}
\toprule
 & \multicolumn{2}{c}{K5 predictor} & \multicolumn{2}{c}{K15 predictor} \\
Goal & Direct & Hops & Direct & Hops \\
\midrule
25 steps & 89.1 & 90.6 & 95.3 & 95.3 \\
50 steps & 32.8 & 59.4 & 31.2 & 56.2 \\
75 steps & 20.3 & 26.6 & 15.6 & 40.6 \\
\bottomrule
\end{tabular}
\end{small}
\end{center}
\vskip -0.1in
\end{table}

This is the first remedy a reader would try, so we tested it. Training a 15-block predictor from scratch diverged; a curriculum that grows the rollout length from 5 to 15 blocks on cached latents of the frozen encoder trains stably. \cref{tab:runA} shows that this predictor does not plan better toward distant goals on its own: direct success at 50 and 75 steps is unchanged or lower. It is, however, a better short-hop planner (95.3\% at 25 steps), and combined with hops it gives the best result at 75 steps in \cref{tab:runA}. This is consistent with \cref{thm:hops}, whose bound improves as the per-hop failure rate $\delta$ falls.

\section{Goals in the other room}
\label{app:rooms}

On TwoRoom, a goal in the other room can only be reached through a door in the wall, usually not along a straight line. We split the LeWM TwoRoom episodes by whether start and goal lie in the same room (\cref{tab:rooms}). Hops help significantly in both groups, so the gain does not come only from goals that can be approached directly.

\begin{table}[t]
\caption{LeWM TwoRoom (released checkpoint, 100 episodes per distance), split by whether start and goal are in the same room. Success in \%; paired: episodes only ours / only direct solves, exact McNemar $p$.}
\label{tab:rooms}
\vskip 0.1in
\begin{center}
\begin{small}
\setlength{\tabcolsep}{3pt}
\begin{tabular}{llcccc}
\toprule
 & Room & $n$ & Direct & Ours & Paired ($p$) \\
\midrule
50 steps & same & 47 & 46.8 & 80.9 & 17/1 ($10^{-4}$) \\
 & other & 53 & 54.7 & 71.7 & 11/2 (0.02) \\
\midrule
75 steps & same & 33 & 27.3 & 90.9 & 21/0 ($10^{-6}$) \\
 & other & 67 & 43.3 & 79.1 & 26/2 ($3\cdot10^{-6}$) \\
\bottomrule
\end{tabular}
\end{small}
\end{center}
\vskip -0.1in
\end{table}

\section{Proofs}
\label{app:proofs}

\paragraph{Proof of \cref{eq:gronwall}.} By the triangle inequality and the Lipschitz property,
\[
e_{k+1} = \lVert F(s_k, a_k) + w_k - F(\hs_k, a_k) \rVert \le \lVert w_k \rVert + L\, e_k \le \bar w + L e_k .
\]
Unrolling gives $e_k \le L^k e_0 + \bar w \sum_{j=0}^{k-1} L^j = L^k e_0 + \bar w (L^k - 1)/(L-1)$. \hfill$\square$

\paragraph{Proof of \cref{prop:curse}.} With equal true costs, $\hat\imath$ minimizes $\varepsilon_i$, so $C_H(a_{\hat\imath}) - \hat C_H(a_{\hat\imath}) = -\min_i \varepsilon_i = \sigma_H \max_i(-\varepsilon_i/\sigma_H)$, and $-\varepsilon_i/\sigma_H$ are independent standard normals. The bound $m_N \le \sqrt{2\ln N}$ follows from Jensen's inequality: for any $\lambda > 0$,
$\exp(\lambda m_N) \le \E \exp(\lambda \max_i Z_i) \le \sum_i \E e^{\lambda Z_i} = N e^{\lambda^2/2}$, so $m_N \le \ln N/\lambda + \lambda/2$, and $\lambda = \sqrt{2 \ln N}$ gives the bound. The limit $m_N/\sqrt{2\ln N} \to 1$ is the classical extreme-value result for Gaussian maxima. \hfill$\square$

\paragraph{Proof of \cref{thm:hops}.} Let $E_i$ be the event that hop $i$ ends in $B_i$, and $E_0$ the sure event. Hop $1$ starts from $x_0 \in B_0$. On $E_1 \cap \dots \cap E_{i-1}$, hop $i$ starts from a state $x \in B_{i-1} \subseteq \mathcal S$, and $w_i$ is reachable from $x$ within $h$ blocks by \cref{ass:path}. The hop planner receives only the encoded observation of $x$, and \cref{ass:hop} bounds its failure probability by $\delta$ for every such $x$ and every history. Conditioning on the history up to the start of hop $i$ and averaging therefore gives $P(E_i^c \mid E_1, \dots, E_{i-1}) \le \delta$. Hence
\[
P\Big(\textstyle\bigcup_i E_i^c\Big) \le \sum_{i=1}^N P\big(E_i^c \cap E_1 \cap \dots \cap E_{i-1}\big) \le \sum_{i=1}^N P(E_i^c \mid E_1, \dots, E_{i-1}) \le N\delta.
\]
The chain rule gives the sharper bound: $P(\bigcap_i E_i) = \prod_{i=1}^N P(E_i \mid E_1, \dots, E_{i-1}) \ge (1 - \delta)^N$, and $(1-\delta)^N \ge 1 - N\delta$. \hfill$\square$

\section{Stability by construction underfits}
\label{sec:structure}

A natural response to \cref{eq:gronwall} is to build a predictor with $L \le 1$. We tried two models with stability guarantees that hold for any learned weights; only the second is non-expansive. They are worth reporting because they fail in an informative way.

\textbf{Exactly passive port-Hamiltonian dynamics.} We gave the model a true phase space $z = (q, p)$, a coercive energy $H(q,p) = \tfrac12\lVert p\rVert^2 + V(q)$ with confining walls outside the data region, and a discrete-gradient integrator, for which
\[
H(z') - H(z) = -h\,\bar g^\top R\, \bar g + h\, \bar y^\top \bar a \;\le\; h\,\bar y^\top \bar a
\]
holds exactly at every step. Unforced rollouts are bounded for any horizon, where the original model diverges. The trained model reached 41\% in the standard setting. The optimizer pushed the damping to its upper bound in every variant we tried, which erases momentum: PushT is overdamped, since a position-commanded agent pushes a block that stops when contact ends. With momentum gone, the latent can only move along the two action directions, and object motion cannot be represented.

\textbf{Non-expansive monotone dynamics.} We replaced the passive part of \cref{eq:hjepa} by the resolvent of a maximal monotone operator, $s^+ = (I + \Delta t\, \mathcal A)^{-1} s$ with $\mathcal A = \nabla\Psi + D - S$, where $\Psi$ is convex, $D \succeq 0$ and $S$ is skew. The resolvent is firmly non-expansive for every step size \citep{winston2020mondeq}, so two rollouts never move apart, and with the orthonormal port the deviation an action sequence causes from the unforced rollout is bounded by the action norm. On cached latents the one-step validation error was 0.21, against 0.047 for the original predictor trained the same way; adding velocity conditioning only brought it to 0.18.

Both models remove the instability and lose too much accuracy to plan. On this task, avoiding long rollouts worked far better than making them safe.

\subsection{Guarantees of the structured models}
\label{app:structure}

\paragraph{Discrete power balance.} For the partitioned discrete gradient used in \cref{sec:structure}, with $\bar p = (p + p')/2$, $\bar g = M^{-1}\bar p$ and $\bar\nabla V$ the Gonzalez discrete gradient of $V$, one step is $q' = q + h(\bar g + G_q \bar a)$ and $p' = p + h(-\bar\nabla V - R\bar g + G_p \bar a)$. Then
$H(z') - H(z) = \bar\nabla V^\top (q' - q) + \bar p^\top M^{-1}(p' - p) = -h\,\bar g^\top R \bar g + h(\bar\nabla V^\top G_q + \bar g^\top G_p)\bar a$, because the terms $\pm h\,\bar\nabla V^\top \bar g$ cancel. With $\bar a = 0$ the energy never increases, and since $H$ is coercive the state stays in a bounded set.

\paragraph{Non-expansive resolvent.} If $\mathcal A$ is monotone, then for $x = (I + \Delta t\mathcal A)^{-1} s$ and $y = (I + \Delta t\mathcal A)^{-1} u$ we have $s - u = (x - y) + \Delta t(\mathcal A x - \mathcal A y)$, so $\langle x - y, s - u\rangle = \lVert x - y\rVert^2 + \Delta t \langle x - y, \mathcal A x - \mathcal A y\rangle \ge \lVert x - y\rVert^2$. This is firm non-expansiveness, and Cauchy-Schwarz gives $\lVert x - y\rVert \le \lVert s - u\rVert$. With the orthonormal port $G$, $\lVert G \bar a\rVert = \lVert \bar a\rVert$, so by induction the displacement caused by any action sequence after $k$ blocks is at most $\Delta t \sum_{j<k} \lVert \bar a_j\rVert$.

\section{Implementation details}
\label{app:impl}

\textbf{Rendering version on Reacher.} The Reacher dataset was rendered with MuJoCo 3.11 or earlier. From MuJoCo 3.14 on, the checkered floor is drawn differently: frames rendered at a dataset state differ from the dataset frame by 18 of 255 per pixel, and in HamJEPA's latent space the difference is larger than one block of motion. Both HamJEPA and LeWM lose about 20 points under the newer renderer (HamJEPA 66.0\% against 84.4\% on the standard benchmark). With dm\_control 1.0.44 and MuJoCo 3.11 the renders match the data exactly (difference below 0.01), and we use that pair for all Reacher results. Cube, also rendered by MuJoCo, is unaffected (difference 0.2 under both versions), and PushT and TwoRoom use other renderers.

\textbf{Reproduction.} Released HamJEPA code with its configuration; PushT, rank 192, ten epochs, batch 128, AdamW at $5\times10^{-5}$, seeds 3072, 7, 11; CEM with 300 samples, 30 iterations, 30 elites, horizon 5. Evaluation on the 500 fixed test episodes of the original protocol. The other tasks use the released ranks and CEM settings (TwoRoom rank 32, Reacher 64, Cube 32; 10 CEM iterations) and the checkpoint epochs of the released evaluation script (TwoRoom 8, Reacher 6, Cube 2). \cref{tab:repro} compares the standard-setting success with the published numbers.

\begin{table}[h]
\caption{Reproduction of HamJEPA on the standard setting (500 test episodes). Published: mean $\pm$ std over three seeds. Ours: three seeds (3072, 7, 11) on every task. LeWM: direct planning on 100 episodes, for the released checkpoint and two seeds we retrained with the released code for 10 epochs.}
\label{tab:repro}
\vskip 0.1in
\begin{center}
\begin{small}

\begin{tabular}{lcccc}
\toprule
 & PushT & TwoRoom & Cube & Reacher \\
\midrule
Published & 90.4 $\pm$ 0.6 & 100.0 $\pm$ 0.0 & 91.9 $\pm$ 1.3 & 86.1 $\pm$ 0.2 \\
Ours & 92.5 $\pm$ 0.6 & 99.7 $\pm$ 0.3 & 90.9 $\pm$ 2.9 & 85.3 $\pm$ 1.1 \\
\midrule
LeWM, released & 89 & 86 & 69 & 77 \\
LeWM, retrained s7 / s11 & 90 / 93 & 86 / 84 & 65 / 68 & 82 / 80 \\
\bottomrule
\end{tabular}
\end{small}
\end{center}
\vskip -0.1in
\end{table}

\textbf{Diagnostics.} Jacobians by central finite differences through the trained model's forward pass, checked against exact properties of the port (unit singular values of the one-step action Jacobian, causality). Exploitation measured by running CEM to convergence and executing both plan and expert actions open-loop in the simulator from the dataset state.

\textbf{Data.} We use each benchmark's own evaluation script and episodes, unchanged, for direct planning and for every baseline. The test episodes are drawn with evaluation seed 42; the switch cost $\phi$ and the TTGS thresholds were selected on episodes drawn with seed 7, which no reported result uses. The graph excludes every episode that contains a test start or goal.

\textbf{Code.} The hop planner, the graph construction and a script that runs the HamJEPA PushT comparison at 50 and 75 steps are available at \url{https://github.com/TalOved1/Short_Hops_WM}.

\textbf{Hop planner.} Nodes: frames at multiples of five steps from 4000 training episodes (test episodes excluded), encoded once by the frozen encoder. Edges: within-episode successor (weight 1) and $k=8$ nearest neighbours with weight $\max(\lVert\Delta s\rVert/d_1, 2)$, kept if $\lVert \Delta s \rVert \le 2 d_1$ (so every neighbour edge costs 2). Dijkstra from the $k$ nearest nodes of the current state to the $k$ nearest nodes of the goal. Hop length $h = 5$ blocks and margin $m = 2$ (chosen on 64 calibration windows drawn with a separate seed); model veto: keep the direct plan if its predicted terminal cost is at most $d_1^2$, applied when $d_1$ is less than half the median random-pair distance. CEM settings as above. The planner is a subclass of the benchmark's CEM solver; it recomputes the evaluation script's test episodes from the evaluation seed and excludes them from the graph. Direct and hop planning use the same episodes and CEM seed, so every comparison is paired. For LeWM we use the released checkpoints with a history of one frame, and encode graph nodes with LeWM's own encoder.

\section{Per-seed results}
\label{app:perseed}

\cref{tab:perseed} gives the per-seed success behind the means of \cref{tab:main}, with a 95\% bootstrap interval over episodes for the mean change in success. Sub-JEPA has one checkpoint per task and appears only in \cref{tab:main}.

\begin{table}[h]
\caption{Per-seed success of direct planning $\to$ ours (\%), and in brackets the 95\% bootstrap interval for the change in success in points, resampling episodes. Same episodes and runs as \cref{tab:main}.}
\label{tab:perseed}
\vskip 0.1in
\begin{center}
\begin{small}
\setlength{\tabcolsep}{4pt}\renewcommand{\arraystretch}{1.15}
\begin{tabular}{lccc}
\toprule
 & 25 steps & 50 steps & 75 steps \\
\midrule
\multicolumn{4}{l}{\textit{HamJEPA} (seeds 3072 / 7 / 11)} \\
PushT & \makecell{90 / 91 / 92 $\to$ 90 / 90 / 91\\[-1pt] \scriptsize{[-1, +0]}} & \makecell{33 / 28 / 27 $\to$ 74 / 67 / 68\\[-1pt] \scriptsize{[+34, +47]}} & \makecell{18 / 14 / 15 $\to$ 60 / 64 / 66\\[-1pt] \scriptsize{[+42, +53]}} \\
TwoRoom & \makecell{100 / 100 / 100 $\to$ 100 / 100 / 100\\[-1pt] \scriptsize{[+0, +0]}} & \makecell{97 / 98 / 94 $\to$ 99 / 99 / 100\\[-1pt] \scriptsize{[+1, +5]}} & \makecell{88 / 90 / 89 $\to$ 100 / 100 / 99\\[-1pt] \scriptsize{[+7, +14]}} \\
Cube & \makecell{92 / 92 / 90 $\to$ 92 / 92 / 90\\[-1pt] \scriptsize{[-1, +1]}} & \makecell{54 / 51 / 52 $\to$ 64 / 62 / 60\\[-1pt] \scriptsize{[+6, +13]}} & \makecell{70 / 69 / 68 $\to$ 76 / 72 / 74\\[-1pt] \scriptsize{[+2, +7]}} \\
Reacher & \makecell{85 / 86 / 89 $\to$ 85 / 87 / 89\\[-1pt] \scriptsize{[-1, +1]}} & \makecell{95 / 96 / 96 $\to$ 96 / 95 / 94\\[-1pt] \scriptsize{[-2, +1]}} & \makecell{94 / 97 / 98 $\to$ 96 / 100 / 97\\[-1pt] \scriptsize{[+0, +3]}} \\
\midrule
\multicolumn{4}{l}{\textit{LeWM} (seeds rel. / 7 / 11)} \\
PushT & \makecell{89 / 90 / 93 $\to$ 90 / 92 / 93\\[-1pt] \scriptsize{[-1, +3]}} & \makecell{42 / 44 / 48 $\to$ 69 / 79 / 74\\[-1pt] \scriptsize{[+21, +37]}} & \makecell{16 / 24 / 15 $\to$ 68 / 75 / 78\\[-1pt] \scriptsize{[+47, +63]}} \\
TwoRoom & \makecell{86 / 86 / 84 $\to$ 86 / 84 / 86\\[-1pt] \scriptsize{[-6, +6]}} & \makecell{51 / 58 / 51 $\to$ 76 / 80 / 81\\[-1pt] \scriptsize{[+19, +33]}} & \makecell{38 / 47 / 38 $\to$ 83 / 85 / 87\\[-1pt] \scriptsize{[+36, +52]}} \\
Cube & \makecell{69 / 65 / 68 $\to$ 70 / 64 / 69\\[-1pt] \scriptsize{[-2, +3]}} & \makecell{49 / 51 / 52 $\to$ 53 / 52 / 50\\[-1pt] \scriptsize{[-2, +4]}} & \makecell{69 / 69 / 67 $\to$ 73 / 73 / 72\\[-1pt] \scriptsize{[+1, +7]}} \\
Reacher & \makecell{77 / 82 / 80 $\to$ 77 / 82 / 83\\[-1pt] \scriptsize{[-1, +3]}} & \makecell{93 / 95 / 95 $\to$ 96 / 97 / 99\\[-1pt] \scriptsize{[-1, +7]}} & \makecell{87 / 86 / 83 $\to$ 100 / 99 / 99\\[-1pt] \scriptsize{[+8, +20]}} \\
\bottomrule
\end{tabular}
\end{small}
\end{center}
\vskip -0.1in
\end{table}

\newpage

\section{Test-time graph search on JEPA latents}
\label{app:ttgs}

Test-time graph search (TTGS; \citealp{opryshko2025ttgs}) plans over a graph of offline states with a learned distance $\hat d$, floored at one step. We adapt it to a frozen JEPA by using latent distance as its distance signal. This is a latent-distance instantiation of TTGS, not a test of TTGS with a learned value function. TTGS takes $\hat d$ from a goal-conditioned value function; we have none, so $\hat d$ is the latent distance in blocks, $\max(\lVert s_i - s_j\rVert / d_1, 1)$. Following TTGS, the graph keeps every pair of nodes over 4000 uniformly sampled nodes, with weight $\hat d$ if $\hat d < \tau$ and $\hat d \cdot 1000^{\hat d / \tau}$ otherwise ($\tau = 5$ blocks), so long edges are penalized rather than removed. The path is computed once per episode. At each replanning step the planner aims at the goal if it is within $T = 2\tau$ blocks, and otherwise at the farthest path node within $T$. CEM, the hop length and the evaluation are as in \cref{tab:ablation}.

On HamJEPA PushT at 75 steps this planner proposes no waypoint in 1078 replanning steps and solves 15.5\% of the 200 episodes, against 17.5\% for direct planning (6 episodes differ, $p = 0.22$) and 60.0\% for our planner (98 / 9 episodes solved only by ours / only by it, $p = 5 \cdot 10^{-20}$). The reason is the saturation of \cref{sec:method}. Between frames 5, 10 and 15 blocks apart, the median latent distance is 2.2, 2.3 and 2.3 blocks, so every goal is within $T$ and is attempted directly. Counting blocks cannot correct this here: a far goal is joined to the start by a single edge whose cost is already the saturated distance. Block counting needs a sparse neighbour graph, where a far goal can only be reached through a chain of short edges, each counted as $\phi$ blocks. Measuring the budget along the guide path instead of by latent distance changes nothing: the path to a far goal is then a single cheap edge, the planner again proposes no waypoint, and it solves 16.0\% of the episodes. Tuning $\tau$ (with $T = 2\tau$) on held-out episodes (\cref{app:floorsel}) does not help. At $\tau = 1.5$ and $2$ the planner proposes waypoints at 78\% and 54\% of replanning steps and solves 9.0\% and 14.0\%, below direct planning on the same episodes (19.0\%, $p = 0.001$ and $0.03$); at $\tau = 3$ it proposes none and matches direct planning. The best value, $\tau = 3$, solves 15.5\% of the test episodes.

\section{Reachability of graph edges}
\label{app:edges}

The planner assumes that every edge it follows joins two states one block apart. We checked this in the PushT simulator for the HamJEPA graph used in \cref{tab:ablation}, with $\phi = 2$. For each sampled edge we reset the simulator to the recorded state of its first node and plan toward the recorded state of its second node, using the simulator itself as the model (as in \cref{tab:simplanner}). The edge counts as crossable if PushT's success test holds against the second state after one block. The test compares the agent and block positions and the block angle, so a crossed edge leaves the agent where the next edge expects it; only velocities are ignored. We sampled three kinds of edges, 200 of each: successor edges, which join consecutive frames of one episode; neighbour edges drawn uniformly; and neighbour edges on the paths the planner actually takes, between frames 15 blocks apart.

All successor edges can be crossed, as they should be (\cref{tab:edges}). Uniformly drawn neighbour edges almost always can, but three quarters of them join states that already pass the success test, so they say little. The edges on the planner's paths are the informative ones: two thirds of them switch between episodes, and 85\% can be crossed. Almost every failure is a neighbour edge longer than half a block in latent distance. Allowing a second block barely helps (86.5\%). The simulator CEM fails on these edges, though a stronger optimizer might cross some of them. With $\phi = 1$ the paths switch episodes more often (82\%), and 91\% of their edges can be crossed, so the larger switch cost does not help by choosing more reliable edges.

\begin{table}[h]
\caption{Edges of the HamJEPA PushT graph checked in the simulator, 200 per kind. Crossable: the second node's state is reached within one block. Near-duplicate: the two states already pass the success test.}
\label{tab:edges}
\vskip 0.1in
\begin{center}
\begin{small}
\begin{tabular}{lccc}
\toprule
Edges & Crossable & Near-duplicate & Median length (blocks) \\
\midrule
Successor & 100\% & 16\% & 1.02 \\
Neighbour, uniform & 98\% & 76\% & 0.26 \\
Neighbour, on paths & 85\% & 22\% & 0.60 \\
\quad shorter than 0.5 blocks & 98\% & -- & -- \\
\quad 0.5 to 1 block & 78\% & -- & -- \\
\bottomrule
\end{tabular}
\end{small}
\end{center}
\vskip -0.1in
\end{table}

\begin{figure}[h]
\centering
\includegraphics[width=\textwidth]{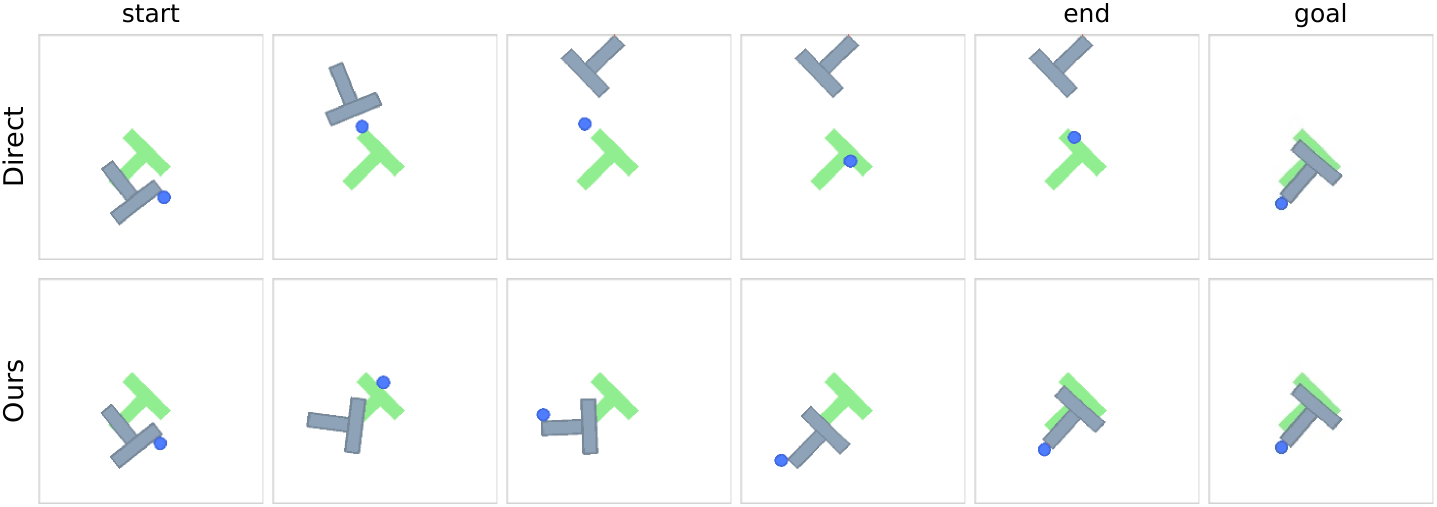}
\caption{One HamJEPA PushT episode at 75 steps, from the same start (seed 3072, first test batch). Frames are evenly spaced over each rollout; the green T is the target pose, shown on the right. Direct planning pushes the block away from the target and ends far from it; our planner turns and slides it into the goal pose. In this batch of 50 episodes, ours solves 32 and direct planning 8.}
\label{fig:traj}
\end{figure}

\section{Route statistics}
\label{app:decomp}

\begin{table}[h]
\caption{Paths of the 200 episodes of \cref{tab:main} (HamJEPA PushT), ours against latent-distance costs: episode switches among the 5 edges to the waypoint, and block progress toward the goal per waypoint hop (standardized units, 95\% bootstrap interval for the difference). The dynamics and cost comparison is in \cref{tab:simplanner}.}
\label{tab:decomp}
\vskip 0.1in
\begin{center}
\begin{small}
\setlength{\tabcolsep}{4pt}
\begin{tabular}{llcc}
\toprule
 & & 50 steps & 75 steps \\
\midrule
\multicolumn{2}{l}{Switches, ours / latent distance} & 1.1 / 2.3 & 1.4 / 2.7 \\
\multicolumn{2}{l}{Progress, ours / latent distance} & 0.34 / 0.23 \scriptsize{[+0.01, +0.21]} & 0.27 / 0.20 \scriptsize{[+0.01, +0.14]} \\
\bottomrule
\end{tabular}
\end{small}
\end{center}
\vskip -0.1in
\end{table}

\section{Compute-matched planning}
\label{app:compute}

Our planner calls CEM 1.47 and 1.67 times as often as direct planning. \cref{tab:compute} gives direct planning that compute or more, and runs our planner with one CEM call per step by dropping the direct call that feeds the veto. More samples do not improve direct planning, and replanning every one or two blocks, with the rest of the plan as CEM's warm start, makes it worse. With one call per step our planner is not significantly different from the full planner. Choosing the waypoint by path cost instead of node count also leaves success unchanged.

\begin{table}[h]
\caption{Compute-matched planning, HamJEPA PushT seed 3072, the 200 episodes of \cref{tab:main}. CEM calls relative to direct planning. Success in \%, and in brackets episodes solved only by the reference / only by the row, exact McNemar $p$; the reference is direct planning for the direct rows and ours for the rest. $^*$The same rule as ``margin only'' in \cref{tab:ablation} (72.0 / 65.0), which also runs the unused direct call; the extra call changes the CEM noise, and the two runs do not differ significantly (paired $p = 0.49$ and $0.68$).}
\label{tab:compute}
\vskip 0.1in
\begin{center}
\begin{small}
\setlength{\tabcolsep}{3pt}
\begin{tabular}{lccc}
\toprule
 & CEM calls & 50 steps & 75 steps \\
\midrule
Direct planning & $1\times$ & 33.0 & 17.5 \\
\quad 600 samples & $2\times$ & 31.5 \scriptsize{(12/9, 0.66)} & 16.5 \scriptsize{(15/13, 0.85)} \\
\quad replan every 2 blocks & $2.5\times$ & 12.0 \scriptsize{(47/5, $10^{-9}$)} & 9.0 \scriptsize{(25/8, 0.005)} \\
\quad replan every block & $5\times$ & 10.5 \scriptsize{(52/7, $10^{-9}$)} & 14.0 \scriptsize{(28/21, 0.39)} \\
\midrule
Ours & $1.47\times$ / $1.67\times$ & 74.5 & 60.0 \\
\quad one CEM call per step (no veto)$^*$ & $1\times$ & 69.5 \scriptsize{(23/13, 0.13)} & 63.0 \scriptsize{(29/35, 0.53)} \\
\quad waypoint by path cost & $1.47\times$ / $1.67\times$ & 74.0 \scriptsize{(10/9, 1.0)} & 58.0 \scriptsize{(22/18, 0.64)} \\
\bottomrule
\end{tabular}
\end{small}
\end{center}
\vskip -0.1in
\end{table}

\textbf{Retrieved actions.} A natural cheaper alternative keeps the true goal as the target and starts CEM from the recorded actions that follow the nearest node on our path, i.e.\ the actions our route would replay. On the episodes of \cref{tab:main} (seed 3072) it solves 36.0\% and 17.0\% at 50 and 75 steps, not significantly different from direct planning (33.0\% and 17.5\%; $p = 0.39$ and $1.0$), against 74.5\% and 60.0\% for ours. Good initial actions do not help; the waypoint target does.

\section{Search budget}
\label{app:budget}

We reran the setting of \cref{tab:exploit} (HamJEPA PushT, seed 3072, 64 windows, ten-block horizon; a new run, so its CEM draws differ) with the number of CEM samples varied from 75 to 1200 and the elites kept at a tenth of them (\cref{tab:budget}). Beyond the default 300 samples the predicted cost of the chosen plan falls further, to about 39, but its true distance to the goal stays 50 to 60 times the expert's and success does not change. The extra search makes plans look better to the model without a resolved gain in success. Splitting the windows by outcome shows why. The share of windows where the chosen plan scores worse than the expert's actions under the model, a search failure, falls from 61\% at 75 samples to 50\% at 300 and 48\% at 1200. The share where it scores better but fails in the simulator stays at 33\% for every budget except 600 (39\%). More search therefore fixes some search failures, while the plans the model wrongly prefers remain.

\begin{table}[h]
\caption{CEM search budget at a ten-block horizon (HamJEPA PushT, 64 windows). Predicted cost of the chosen plan (the expert's actions score 30.1), its true final distance to the goal in the simulator (expert: 2.1), and plan success. Paired against 300 samples: windows solved only with the given budget / only with 300, exact McNemar $p$.}
\label{tab:budget}
\vskip 0.1in
\begin{center}
\begin{small}
\begin{tabular}{lcccc}
\toprule
Samples & Pred.\ cost & True dist. & Success (\%) & vs 300 ($p$) \\
\midrule
75 & 59.3 & 160.1 & 7.8 & 1/12 ($3\cdot10^{-3}$) \\
150 & 46.1 & 143.9 & 23.4 & 3/4 (1.0) \\
300 & 44.6 & 132.7 & 25.0 & -- \\
600 & 38.7 & 119.1 & 20.3 & 4/7 (0.55) \\
1200 & 39.8 & 110.1 & 28.1 & 7/5 (0.77) \\
\bottomrule
\end{tabular}
\end{small}
\end{center}
\vskip -0.1in
\end{table}

\section{Choice of the switch cost}
\label{app:floorsel}

We chose the cost $\phi$ of a neighbour edge on HamJEPA PushT, seed 3072, using episodes drawn with a different evaluation seed from every reported result (\cref{tab:floorsel}). At 75 steps every value we tried (2, 3 and 5) scores above $\phi = 1$, significantly for 2 and 5 ($p = 0.008$ and $0.005$) but not for 3 ($p = 0.09$), and they do not differ from each other; at 25 steps no value changes the outcome of more than one episode. We use $\phi = 2$, the smallest of the tied values, unchanged for every model and task.

\begin{table}[h]
\caption{Selection of the switch cost $\phi$ on held-out HamJEPA PushT episodes (200 per distance, an evaluation seed not used for any reported result). Success in \%; paired: episodes solved only with the given $\phi$ / only with $\phi = 1$, exact McNemar $p$.}
\label{tab:floorsel}
\vskip 0.1in
\begin{center}
\begin{small}
\begin{tabular}{lccc}
\toprule
 & 25 steps & 75 steps & Paired at 75 ($p$) \\
\midrule
Direct planning & 94.0 & 19.0 & -- \\
$\phi = 1$ & 94.5 & 51.0 & -- \\
$\phi = 2$ & 94.0 & 61.0 & 36/16 (0.008) \\
$\phi = 3$ & 94.0 & 57.5 & 31/18 (0.09) \\
$\phi = 5$ & 94.0 & 61.0 & 33/13 (0.005) \\
\bottomrule
\end{tabular}
\end{small}
\end{center}
\vskip -0.1in
\end{table}

\section{Ablations}
\label{sec:ablations}

\cref{tab:ablation} varies one component of the final planner at a time on HamJEPA (seed 3072, the same 200 episodes per distance as \cref{tab:main}).

\begin{table}[h]
\caption{Ablations of the final planner ($\phi = 2$) on HamJEPA PushT, seed 3072, official evaluation, 200 paired episodes per distance. Each row changes one setting. Success in \%, and in brackets episodes solved only by ours / only by the row, with exact McNemar $p$. The waypoint baselines are from the distance-weighted planner and are not paired with ours.}
\label{tab:ablation}
\vskip 0.1in
\begin{center}
\begin{small}
\setlength{\tabcolsep}{2.5pt}
\begin{tabular}{lccc}
\toprule
 & 25 steps & 50 steps & 75 steps \\
\midrule
Direct planning & 90.0 & 33.0 & 17.5 \\
Ours ($h = 5$, $m = 2$, veto, $k = 8$) & 90.0 & 74.5 & 60.0 \\
\midrule
hop length $h=3$ & -- & 57.0 \scriptsize{(49/14, $10^{-5}$)} & 50.0 \scriptsize{(49/29, 0.03)} \\
hop length $h=7$ & -- & 54.0 \scriptsize{(49/8, $3\cdot10^{-8}$)} & 39.5 \scriptsize{(70/29, $5\cdot10^{-5}$)} \\
margin only (no veto) & 84.0 \scriptsize{(14/2, 0.004)} & 72.0 \scriptsize{(22/17, 0.52)} & 65.0 \scriptsize{(26/36, 0.25)} \\
veto only ($m=0$) & 90.5 \scriptsize{(0/1, 1.0)} & 73.5 \scriptsize{(5/3, 0.73)} & 61.0 \scriptsize{(13/15, 0.85)} \\
$k = 4$ neighbours & -- & 70.0 \scriptsize{(16/7, 0.09)} & 64.0 \scriptsize{(26/34, 0.37)} \\
$k = 16$ neighbours & -- & 69.5 \scriptsize{(17/7, 0.06)} & 48.5 \scriptsize{(45/22, 0.007)} \\
graph from 2000 episodes & -- & 64.0 \scriptsize{(26/5, $2\cdot10^{-4}$)} & 54.0 \scriptsize{(38/26, 0.17)} \\
graph from 1000 episodes & -- & 57.5 \scriptsize{(44/10, $3\cdot10^{-6}$)} & 51.0 \scriptsize{(45/27, 0.04)} \\
\midrule
Random waypoints (3 seeds) & -- & 19.5 & 9.8 \\
Interpolated waypoints (3 seeds) & -- & 24.3 & 10.0 \\
\bottomrule
\end{tabular}
\end{small}
\end{center}
\vskip -0.1in
\end{table}

\cref{tab:mech} tests the final planner ($\phi = 2$) against matched graph baselines and separates the two places where edge costs enter: the trigger, which offers a waypoint when the goal is more than $h + m$ blocks away, and the route, whose $h$-th node becomes the waypoint. All rows use the same graph nodes, guards, hop length and CEM.

\begin{table}[h]
\caption{Graph baselines and mechanism, final planner, HamJEPA PushT seed 3072, the 200 episodes of \cref{tab:main}. Success in \%; paired: episodes solved only by ours / only by the row, exact McNemar $p$.}
\label{tab:mech}
\vskip 0.1in
\begin{center}
\begin{small}
\setlength{\tabcolsep}{3pt}
\begin{tabular}{lcccc}
\toprule
 & \multicolumn{2}{c}{50 steps} & \multicolumn{2}{c}{75 steps} \\
\cmidrule(lr){2-3} \cmidrule(lr){4-5}
 & Succ. & Paired ($p$) & Succ. & Paired ($p$) \\
\midrule
Direct planning & 33.0 & 88/5 ($10^{-20}$) & 17.5 & 96/11 ($4\cdot10^{-18}$) \\
Latent-distance costs & 57.0 & 41/6 ($2\cdot10^{-7}$) & 44.0 & 58/26 ($6\cdot10^{-4}$) \\
Successor edges only & 62.5 & 36/12 ($7\cdot10^{-4}$) & 40.5 & 58/19 ($10^{-5}$) \\
Neighbour cost $\phi = 1$ & 69.0 & 17/6 (0.03) & 46.5 & 40/13 ($3\cdot10^{-4}$) \\
All edges cost 1 & 66.5 & 23/7 (0.005) & 49.0 & 40/18 (0.005) \\
\midrule
Block counts for the trigger only & 61.0 & 36/9 ($7\cdot10^{-5}$) & 44.5 & 51/20 ($3\cdot10^{-4}$) \\
Block counts for the route only & 71.5 & 11/5 (0.21) & 62.0 & 23/27 (0.67) \\
Ours (block counts, $\phi = 2$) & 74.5 & -- & 60.0 & -- \\
\midrule
\multicolumn{5}{l}{\textit{$\phi$ on these episodes (selection used other episodes, \cref{app:floorsel})}} \\
$\phi = 0.5$ / 1.5 & \multicolumn{2}{c}{64.0 / 72.0} & \multicolumn{2}{c}{42.0 / 56.0} \\
$\phi = 3$ & 74.5 & 2/2 (1.0) & 66.5 & 12/25 (0.05) \\
\bottomrule
\end{tabular}
\end{small}
\end{center}
\vskip -0.1in
\end{table}

\textbf{Graph baselines and mechanism.} Ours significantly beats the four graph baselines at both distances, including one where all edges cost 1. Following recorded episodes only is the weakest graph at 75 steps, so switching between episodes is needed, and charging two blocks per switch works better than one. The gain comes from the route. Block counts used only in the trigger leave success near the latent-distance graph, and block counts used only for the route are not significantly different from ours. On PushT the latent-distance graph already proposes a waypoint for almost every distant goal (\cref{tab:calib}); it loses by choosing worse paths. Its paths switch between episodes about twice as often, and its hops move the block less toward the goal (\cref{app:decomp}). Among the values of $\phi$, 3 is better than 2 at 75 steps on these episodes; we keep $\phi = 2$, selected on separate episodes.

\textbf{Hop length.} Success peaks at $h = 5$, the length of the training rollouts, and falls on both sides at both distances, significantly in every cell. This is consistent with the trade-off suggested by \cref{thm:hops}. Shorter hops add failure terms, and longer hops leave the horizon in which the model is reliable. Changing $h$ also changes the prediction horizon and the length of each executed plan, so this ablation does not isolate the two effects.

\textbf{Edge weights.} Counting blocks instead of summing distances is the largest gain among the edge-weight variants, about 17 points at 50 steps and 16 at 75 (\cref{tab:mech}), and leaves the standard setting untouched, as the calibration in \cref{tab:calib} predicts.

\textbf{Guards near the boundary.} Without the veto, the planner sometimes aims at a waypoint when the goal is already within reach and loses six points at 25 steps (84.0 against 90.0, $p = 0.004$). The veto alone keeps the standard setting, and the margin adds nothing measurable on top of it. At 50 and 75 steps neither guard changes the result significantly, and without the veto success at 75 steps is five points higher, also not significantly. On LeWM PushT, with the earlier planner, the margin alone was not enough either. On LeWM TwoRoom the veto is uninformative, because one block of latent motion is almost as large as the distance between random states; with it, the planner rarely used a waypoint and kept only a fraction of the gain. The data-derived switch in \cref{sec:method} selects the right setting in every case we tested.

\textbf{Which waypoints.} Hops help only if each waypoint is reachable from the last. Replacing the graph path by a random dataset frame, or by the dataset frame nearest to the straight line between the current and the goal latent, keeps everything else of the planner fixed, yet lowers success below direct planning at both distances (\cref{tab:ablation}, distance-weighted planner). Short hops are not useful by themselves; the path through the data is what makes them work.

\textbf{Neighbours and data.} A denser graph ($k = 16$) loses 11.5 points at 75 steps, and a sparser one ($k = 4$) is not significantly different from $k = 8$. Success decreases at the smaller dataset sizes we tested: graphs from half or a quarter of the episodes lose 6 to 17 points, significantly in three of the four cells. With fewer episodes the graph offers fewer routes, and route choice is where the gain comes from (\cref{tab:mech}). This is the coverage the method needs (\cref{sec:conclusion}).

\end{document}